\pdfoutput=1

\documentclass[11pt]{article}
\usepackage{amsmath}

\usepackage[preprint]{acl}

\usepackage{times}
\usepackage{latexsym}

\usepackage[T1]{fontenc}

\usepackage[utf8]{inputenc}

\usepackage{microtype}

\usepackage{inconsolata}

\usepackage{graphicx}

\title{Evaluating Domain-Specific Language Models for\\Medical Report-Trial Linkage on a Large Expert-Curated Dataset:\\A Case Study on Schizophrenia Trials}

\author{
  Joshua Oehms$^{1}$\thanks{Corresponding author: \texttt{joshua.oehms@tum.de}},
  Alessandro Rodolico$^1$,
  Juraj Vladika$^1$,\\
  {\bf Alexandre Mercier$^1$,
  Irene Bighelli$^1$,
  Johannes Schneider-Thoma$^1$,}\\
  {\bf Farhad Shokraneh$^2$,
  Stefan Leucht$^1$,
  Florian Matthes$^1$}\\
  $^1$Technical University of Munich, Munich, Germany \\
  $^2$Systematic Review Consultants LTD, Oxford, United Kingdom 
}

\begin{document}
\maketitle
\begin{abstract}
In evidence-based medicine, published reports on clinical trials are often never linked to their corresponding trial, a gap that undermines the systematic reviews and meta-analyses built on this evidence. Because no suitable benchmark existed to study this problem, we constructed one from a Cochrane-originating schizophrenia study-based register, spanning $23{,}696$ reports and $16{,}125$ trials, and use it to evaluate state-of-the-art general-purpose and biomedical embedding models under a realistic, noisy, partially multilingual retrieval setting. Additionally, we show that contrastive fine-tuning alone already substantially improves report-trial linkage performance, raising R@1 from $.788$ for the largest domain-specific model evaluated (7B parameters) to $.848$ with a model 60$\times$ smaller. This fine-tuned model also outperforms OpenAI's much larger general-purpose text-embedding-3-large model. Training on human-annotated medical concepts further improves the model's ability to extract those concepts, with limited benefit for the linkage task itself. Code and data are available at
\url{https://github.com/josh-oo/report-trial-linkage-benchmark}.
\end{abstract}

\section{Introduction}
In evidence-based medicine, systematic reviews (SRs) and meta-analyses represent the highest standard for assessing the combined evidence from clinical trials. However, conducting them is financially expensive and time-consuming \cite{michelson2019}.

One of the challenges when searching scientific databases and trial registries for relevant clinical trials is finding the linked publications \cite{holt2026enhancing}. Often results are never published or are published with a significant delay \cite{manzoli2014nonpublication} and sometimes publications are never linked to the corresponding trial \cite{salholz2022results}. Linking publications to trials is, therefore, a task requiring extensive manual processes \cite{bashir2017srtriallinkage}. 

To facilitate efficient production of systematic reviews, information specialists in the \textit{Cochrane Collaboration} propose and maintain so-called \textit{study-based registers} \cite{shokraneh2019meerkat, shokraneh2017studybasedregisters}, databases of publications on a dedicated medical domain grouped by trials. One of the leading groups conducting SRs in the field of schizophrenia actively maintains such a database and kindly provided us with their data for benchmarking.

While related work typically frames this challenge as trial-publication linkage, starting from a registered trial and searching for its matching publications \citep{bashir2017srtriallinkage}, we argue that a more realistic setting in the context of study-based register creation is report-trial linkage, since reports are frequently encountered before the corresponding trial has been registered anywhere. Rather than beginning with the trial, we start from an incoming report (which may be a scientific publication but also broader items such as retraction notices or comments) and map it to its corresponding trial. The aforementioned group searches scientific databases for relevant reports twice a year and, after manual screening, adds the surviving reports to the study-based register, linking each to its corresponding trial (see Section~\ref{sec:dataset} for details on how these ground-truth links are created).

Based on this study-based register, we construct a new benchmark, consisting of expert-curated entries offering a high-quality and more realistic evaluation setting than prior synthetically created datasets. This addresses the gap in benchmark datasets that allow AI applications in the maintenance of study-based registers to be studied under realistic conditions. Beyond the absence of a suitable dataset, it remains unclear how well general-purpose and biomedical-domain-adapted embedding models actually perform in this specialized task, where inputs are short, clinically dense, occasionally multilingual, and evaluation must reflect realistic retrieval conditions rather than synthetic positive/negative pairs. We treat this as an open evaluation question and benchmark a broad range of current embedding approaches (general-purpose and biomedical) under conditions that mirror real workflows. Given this gap, we further hypothesize that task-specific fine-tuning can close it, and therefore also fine-tune and evaluate task-specific models.

Overall, our contributions are threefold:
\begin{itemize}
    \item We construct a novel, large-scale, expert-curated benchmark for report-trial linkage.
    \item We systematically evaluate a broad range of embedding models on this benchmark under realistic retrieval conditions.
    \item We show that contrastive fine-tuning, optionally combined with a multi-task objective, substantially improves linkage performance.
\end{itemize}

\section{Related Work}
In the literature, trial-publication linkage is usually considered an information retrieval task. However, the linking approaches differ in the information used for the final candidate ranking. \citet{dunn2018conceptlinking} for example used extracted and normalized medical concepts while \citet{holt2025trialidbased} and \citet{holt2026enhancing} focused on the trial registration IDs. \citet{pan2024cancercasestudy} did a case study on cancer trials and used fine-tuned neural embedding models. \citet{liu2022identifying} transformed the linkage challenge into a binary classification task and used six token-level distance features to train random forest classifiers. \citet{goodwin2018deephighwaynetworks} used a learning-to-rank approach leveraging deep highway networks to tackle the publication linkage. \citet{li2021automatelinkage} instead created keyword-based search queries leveraging trial metadata, such as interventions and conditions, to pre-filter possible publications in a first stage, before using pre-trained sentence embeddings in a second stage.

\paragraph{Benchmarks}
Similar benchmarks that include trial-publication linkage have been constructed already. \citet{xu2025pubmedkgbrenchmark} built a knowledge graph mapping \textit{PubMed} articles to clinical trials and patents. \citet{wang2025leadsbenchmark} created a dataset for training a foundation model on medical literature tasks including links between medical articles and trial registries.
The largest benchmark dataset \textit{TrialPanorama} \cite{wang2025trialpanoramabenchmark} containing more than one million clinical trials also links them to result publications for training purposes. However, their official benchmarks focus on more high-level literature review tasks. Also, all of these datasets lack two aspects. First, they only link to \textit{PubMed} articles and mainly use ClinicalTrials.gov. Second, they are automatically scraped and rely on already existing links between articles and trial registries. 

\paragraph{Medical Article Representation}
\label{section:representing_reports}
We use vector representations to calculate similarities between trials and publications. For representing medical texts, \textit{BM-25} \cite{robertson1995okapibm25}, \textit{TF-IDF}, and various domain-specific transformers \cite{waswani2017attention} such as \textit{BioBERT} \cite{lee2020biobert}, \textit{SciBERT} \cite{beltagy-etal-2019-scibert}, \textit{BioMedBERT} \cite{gu2021pubmed}, and \textit{Specter(2)} \cite{specter2020cohan, singh2023specter2} have already been widely used~\cite{tenti2025contreviews, mao2024dense, di2017bm25approach, alharbi2017tfidranking, pan2024cancercasestudy}. However, since our corpus includes multilingual documents, we focus on the mentioned dense-retrieval models instead of bag-of-word methods as transformers are known to be able to handle cross-lingual tasks well \cite{litschko2022crosslingual}. In addition to the mentioned models we also evaluate a state-of-the-art biomedical retrieval model (\textit{BMRetriever} \cite{xu2024bmretriever}) on different scales. 

Crucially, while prior benchmarks typically rely on automatically scraped trial-to-publication links, we evaluate these models against the noisy, real-world complexities of prospective report-to-trial matching. 

\section{Methodology}

\subsection{Dataset}
\label{sec:dataset}

Human researchers approach the report-trial linkage roughly by following these steps. First, they screen title and abstract for a trial registration ID. If one is found, the database is searched for trials carrying that ID. However, many reports do not contain a trial registration ID (up to 75\% according to \citet{salholz2022results}). A few reports reference trial acronyms instead, which may be mentioned in the title or abstract. If neither an ID nor an acronym resolves the report, the citations are screened to see if another report of an existing (suitable) trial is mentioned. Finally, if uncertainties remain or no suitable citation was found, the existing trials are searched for similar interventions. A report is assigned to a candidate trial if the match is corroborated by further criteria such as the number of participants, the condition, and the reported outcomes; otherwise a new trial record is created and the report becomes its first report. Each link is decided by a single information specialist, without a second independent annotation or adjudication step. This way, the group has so far added more than $20{,}000$ schizophrenia randomized controlled trials and more than $30{,}000$ linked reports to their database, from which we construct our benchmark.

Since, to the best of our knowledge, no public dataset for large-scale report-trial linkage in the context of study-based registers exists, we compile a new dataset based on reports and human-extracted medical concepts collected by the aforementioned schizophrenia research group. The reports included in their database were retrieved iteratively between 2000 and 2025 using bibliographic databases such as \textit{MEDLINE}\footnote{\url{https://www.nlm.nih.gov/medline}}, \textit{PubMed}\footnote{\url{https://pubmed.ncbi.nlm.nih.gov}}, \textit{PsycINFO}\footnote{\url{https://www.apa.org/pubs/databases/psycinfo}}, \textit{CENTRAL}\footnote{\url{https://www.cochranelibrary.com/central/}}, \textit{CINAHL}\footnote{\url{https://www.ebsco.com/products/research-databases/cinahl-database}}, \textit{Embase}\footnote{\url{https://www.elsevier.com/products/embase}}, \textit{\url{ClinicalTrials.gov}}, and the \textit{WHO}\footnote{\url{https://trialsearch.who.int}} clinical trial registration platform. 
By normalizing and tidying this data source, we built a clean dataset that can be used to evaluate and train models on report-trial linkage or related tasks. We excluded all reports missing either a title or abstract field. For legal reasons, we also had to exclude reports restricted by copyright. Although every effort was made to deduplicate reports, the original database includes some near-duplicates. Since matching these duplicates to their corresponding study is trivial, we removed them from the dataset.

The remaining items in the tidy dataset still comprise $23{,}696$ reports belonging to $16{,}125$ trials, averaging $1.47$ reports per trial. The largest trial is linked to $172$ reports. In rare cases one trial can contain reports in different languages, such as English, Chinese, German, Italian, Spanish, and Japanese. Table~\ref{tab:lang_distribution} shows the language distribution of non-English content. The large number of trials with only one assigned report ($13{,}366$) is also worth mentioning. This is due to the fact that trials stored in the study-based register are not necessarily linked to a record in a trial registry. Some trials publish reports even before the trial is officially registered in a registry. In contrast to existing work, which typically uses trial registries such as ClinicalTrials.gov as the ground-truth source for trials, our data comes from a study-based register where trials are derived from their reports. Every report implies an existing trial, not the other way around. This reframes our task as report-trial linkage rather than the more commonly studied trial-publication linkage; the register setting is inherently more complex, since candidate trials exist only insofar as they have already been derived from earlier reports.

\begin{table}[t]
\centering
\begin{tabular}{ccccccc}
\hline
\textbf{zh} & \textbf{de} & \textbf{nl} & \textbf{fr} & \textbf{es} & \textbf{it} & \textbf{ja} \\
\hline
 5427 & 45 & 20 & 14 & 7 & 6 & 6  \\
\hline
\end{tabular}
\caption{Number of documents containing non-English text. Languages with only one occurrence (ru / ko / pl / th / fa) are not included. The remaining $18{,}166$ reports ($76.7\%$) are in English.}
\label{tab:lang_distribution}
\end{table}

The data comprises items from more than $3{,}500$ distinct journals. In addition to the trial registries, the largest sources are \textit{Schizophrenia Research} ($1{,}233$ reports), \textit{Schizophrenia Bulletin} ($803$ reports), and the \textit{Medical Journal of Chinese People's Health} ($574$ reports).
$9{,}998$ items are considered \textit{full papers} and $3{,}662$ are \textit{abstracts only} without additional documents. The remaining item categories are not further specified and may be trial registration records, author correspondences, errata or dissertations. $1{,}417$ (6\%) reports mention trial registration IDs which makes matching them to their corresponding trials trivial.

\begin{figure}[h]
    \centering
    \includegraphics[width=\linewidth]{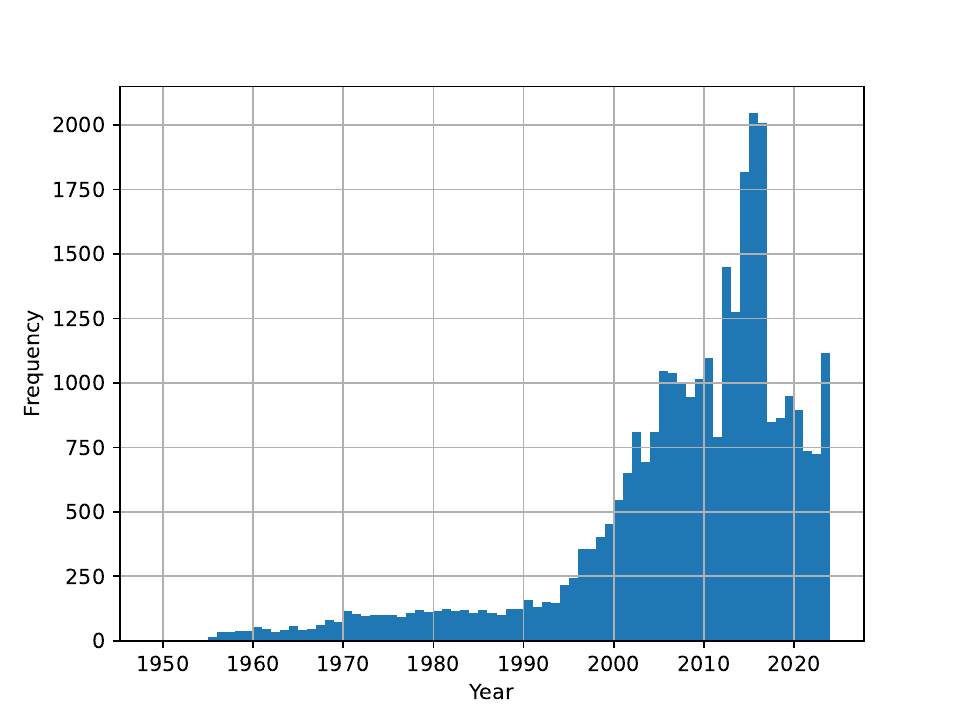}
    \caption{The temporal distribution (by publication date) of included reports. The sharp bend after 1990 and the spikes in the early 2010s align with previous observations \cite{soares2020publicationtrends}}
    \label{figure:temp_distribution}
\end{figure}

As can be seen in Figure~\ref{figure:temp_distribution}, the reports' publication dates cover a period from 1949 to 2025. The sharp bend in the late 1990s aligns with observations from previous research \cite{soares2020publicationtrends} and is probably related to the rise of evidence-based therapies in this period.

\paragraph{Medical Concepts}
For each trial, the database holds medical concepts of different categories. These are \textit{interventions} ($1{,}824$ unique interventions), \textit{outcomes} ($5{,}632$ unique outcomes), and the population aspect split into \textit{number of participants} ($621$ unique values) and \textit{condition} ($187$ unique conditions).

In the original study-based register the medical concept's descriptions often contain additional information used for internal purposes and indexing reasons. We clean these descriptions. For example, the intervention \textit{CBT: Cognitive Behavior Therapy \{BEH\} \{PSY\}} is normalized to \textit{cognitive behavior therapy}.

As all the concepts were extracted at the trial-level, some reports do not explicitly mention certain concepts in their title or abstract. Therefore, in our dataset, we differentiate between explicitly mentioned and unmentioned concepts.

For the \emph{intervention}, \emph{condition}, and \emph{outcome}
aspects, we use fuzzy string matching via the partial ratio
implementation of \texttt{rapidfuzz}\footnote{\url{https://github.com/rapidfuzz/RapidFuzz}}
(an Indel/Levenshtein-based similarity over the best-matching
substring). Rather than a single fixed cutoff, we apply a
length-adaptive threshold
\[
  \theta(c) = 100 - \min\left(\frac{|c|}{2},\ 20\right),
\]
where $|c|$ is the character length of the concept string $c$. Short
concept strings therefore require a near-exact match ($\theta$ close to $100$), while longer strings are matched more leniently, down to a floor of $\theta = 80$ for strings of $40$ characters or more. A concept is marked as explicitly mentioned if $\text{partial\_ratio}(c, \text{report}) \geq \theta(c)$.

The \emph{number of participants} aspect is matched numerically rather than via string similarity: we extract all integers from the report text (after normalizing spelled-out numbers, e.g.\ ``fifty'' to $50$) and mark the concept as explicit if the target value matches any extracted number or the sum of up to three consecutive neighboring numbers. This additionally accounts for reports that state group-wise participant counts rather than the total (e.g.\ ``25 participants in the intervention group and 25 in the control group'' for a trial with 50 total participants).

If a concept was still not found via fuzzy or numeric matching, we
checked for known abbreviations and synonyms. Abbreviations are
resolved automatically from the source database's own annotation
convention, in which concept descriptions are frequently formatted
as \texttt{ABBR: Full Description} (e.g. \emph{CBT: Cognitive
Behavior Therapy}); we parse this pattern to register the
abbreviation as a synonym of the full description. We additionally
supply a small hand-curated list of domain synonyms not captured by
this pattern (e.g. brand and generic drug names such as
\emph{quetiapine} / \emph{Seroquel}, or spelling variants such as
\emph{benzatropine} / \emph{benztropine}), covering $13$ pairs in
total. A concept is marked as explicit if any of its registered
synonyms occurs as a substring of the (normalized) report text.

Table~\ref{tab:availability} shows how many explicitly mentioned
concepts have been found in the reports eventually. In the final
dataset each report is linked to at least one medical concept.

Each dataset entry is keyed by a \textit{Report ID} and links a report's title/abstract, authors, and database addition date to its parent Trial ID, along with the associated medical concepts (participants, conditions, interventions, and outcomes). The addition date is used later to model the temporal, sequential nature of report assignment.

\begin{table}[ht]
  \centering
  \begin{tabular}{lrrr}
    \hline
    \textbf{Concept} & \textbf{Avail. (\%)} & \multicolumn{2}{c}{\textbf{Values per report}} \\
     & & \textbf{Avg} & \textbf{Max} \\
    \hline
    \#Participants & 53.4 & 0.53 & 2 \\
    Condition    & 79.1 & 1.35 & 7 \\
    Intervention & 84.4 & 1.69 & 8 \\
    Outcome      & 71.0 & 3.05 & 52 \\
    \hline
  \end{tabular}
  \caption{Availability of concept per category. Avail. (\%) quantifies the ratio of reports with at least one concept value in this concept-category.}
  \label{tab:availability}
\end{table}

\subsection{Information Retrieval}
We formalize report-trial linkage as a time-aware retrieval task. Let $S = \{s_1, \dots, s_n\}$ denote the set of trials in the register, and let $R_s$ denote the set of reports linked to trial $s$. Each report $r \in R_s$ has an associated addition date $t_r$, reflecting when it was added to the register. At any point in time $t$, the set of \emph{candidate trials} is $S_t = \{s \in S : \exists\, r \in R_s \text{ with } t_r < t\}$, i.e.\ all trials that already have at least one report preceding $t$. Given a new, incoming \emph{query report} $r^*$ with addition date $t^* = t_{r^*}$, the task is to identify the trial $s^* \in S_{t^*}$ to which $r^*$ truly belongs, using only information available up to $t^*$. We approach this as a ranking problem: for each query report $r^*$, we compute a score $\mathrm{score}(r^*, s)$ for every candidate trial $s \in S_{t^*}$ and rank all candidates accordingly, treating $s^*$ as the single correct target.

We represent trial $s$ at time $t$ as the centroid $C_{s,t}$ of the embeddings of its reports $R_{s,t} \subseteq R_s$ added by time $t$, where $e$ is an embedding function taking the concatenated title and abstract as input.

\begin{equation}
    \label{formula:centroid}
    C_{s,t} = \frac{1}{|R_{s,t}|} \sum_{r \in R_{s,t}} e(r_{title} + r_{abstract})
\end{equation}

This requires storing a single vector per candidate trial rather than one per report; we compare against a nearest-neighbor variant in Section~\ref{sec:results}.

As discussed in Section~\ref{sec:dataset}, a large share of trials in the dataset consists of only a single report. Since we represent each trial as a centroid of its previous reports, the chronologically first report of any trial has no prior report to form a centroid against and is therefore uninformative as a \emph{query} for the retrieval task. We consequently exclude these first reports from evaluation. Concretely, this leaves $7{,}571$ evaluable query reports ($32.0\%$ of all $23{,}696$ reports), stemming from the $2{,}759$ trials that contain two or more reports. The $13{,}366$ single-report trials do not contribute any query reports, but their centroids are still retained among the retrieval \emph{candidates}, where they act as distractors introducing realistic noise that any new report could plausibly, but incorrectly, be matched to.

As traditional baselines, we use TF-IDF rather than BM-25, since BM-25 returns pairwise scalar scores rather than independent per-report vectors. We restrict the vectorizer to the $768$ most frequent features, so that it can be scored by the same pipeline as all other models at a dimensionality matching the BERT\textsubscript{BASE}-scale models. Materializing the full vocabulary as dense vectors was infeasible at the scale of our candidate pool. The TF-IDF rows are therefore a controlled-dimensionality baseline rather than a tuned sparse-retrieval system, and a full-vocabulary implementation would likely perform better. The TF-IDF vectorizer is trained on a word-level tokenizer. We use the concatenated string $r_{title} + r_{abstract}$ as input first and train a second vectorizer which directly uses the linked medical concepts as tokens.

\subsection{Contrastive Learning}
\label{sec:contrastive}
We fine-tune embedding models using supervised in-batch contrastive learning \citep{khosla2020supervised} based on the similarities of the normalized CLS token $t_\text{cls}$, treating reports assigned to the same trial as positives. Populating the batch, we sample pairs of reports from the same trial, shuffling them every epoch. Multiple pairs are added to one batch, and all remaining samples in the batch that do not belong to one trial are used as negative samples for this trial. Since larger batch sizes are known to improve performance in contrastive learning tasks, we use the maximum batch size fitting on a single A100 GPU (40GB VRAM), which was $128$. For the temperature $\tau$, we use learnable parameters making them adaptable to the demands of the individual tasks \cite{radford2021clip}.

The loss is defined generically over a query embedding and a set of candidates, since we apply it both to report--report pairs and, in Section~\ref{sec:aspects}, to report--concept pairs. For a report $r$ with query embedding $t$, let $\mathcal{P}$ be the candidates that are positives for $r$, $\mathcal{N}$ the remaining ones, and $\mathcal{K} = \mathcal{P} \cup \mathcal{N}$ the full candidate set. Let $s_j$ denote the cosine similarity between $t$ and candidate $j$. Equation~\ref{formula:contrastive} gives the per-report loss, in the $\mathcal{L}_\text{out}$ formulation of \citet{khosla2020supervised}, which averages over positives.

\begin{equation}
\label{formula:contrastive}
\mathcal{L}(t, \mathcal{P}, \mathcal{K}) = -\frac{1}{|\mathcal{P}|} \sum_{j \in \mathcal{P}}
\log \frac{\exp\!\left(s_{j}/\tau\right)}
          {\sum_{k \in \mathcal{K}} \exp\!\left(s_{k}/\tau\right)}
\end{equation}

In the report--report case the query is the report's CLS embedding $t_\text{cls}$, the positives $\mathcal{P}_\text{cls}$ are the other reports of the same trial in the batch, and $\mathcal{K}_\text{cls}$ additionally contains the remaining reports of the batch. Models are optimized on the mean of the per-report loss over the batch.

\subsection{Aspect Aligned Embeddings}
\label{sec:aspects}
It is known that language models benefit from multi-task transfer learning \cite{raffel2020t5transfer, aribandi202ext5transfer}. Since researchers already leverage normalized medical concepts to solve the trial-publication linkage task \cite{dunn2018conceptlinking}, we hypothesize that incorporating these concepts within a multi-task regime may further improve performance and align computer-generated representations with human intuition. While still using a single embedding model, we train it on four additional embedding tasks \cite{sun2024multigranularity}, one for each concept category, making the model pay more attention to the medical concepts. According to the literature, we call the four medical concept categories \textit{aspects} \cite{kong2022multiaspect}. For each category we add a new token to the tokenizer and the model. We then prefix all model inputs with those newly initialized aspect tokens $t_p, t_c, t_i, t_o$.

Equation~\ref{formula:combined} describes the combined per-report loss over the aspect token set $A = \{p, c, i, o\}$. Both terms are instances of Equation~\ref{formula:contrastive} with different queries and candidates: for aspect $a$, the query is the report's aspect-token embedding $t_a$, the candidate set is the set of possible aspect values $\mathcal{K}_a$, and the positives $\mathcal{P}_a \subseteq \mathcal{K}_a$ are the values annotated for this report.

\begin{equation}
\label{formula:combined}
\mathcal{L}_r = \mathcal{L}(t_\text{cls}, \mathcal{P}_\text{cls}, \mathcal{K}_\text{cls})
+ \frac{1}{|A|}\sum_{a \in A} \mathcal{L}(t_a, \mathcal{P}_a, \mathcal{K}_a)
\end{equation}

A report may have several annotated values for an aspect, or none (Table~\ref{tab:availability}), so $\mathcal{P}_a$ may contain more than one value or be empty. In the first case all annotated values act as positives at once and the loss averages over them; in the second the report contributes zero to that aspect's term. Since the batch mean is taken over all reports rather than over annotated reports only, each aspect contributes in proportion to its availability in Table~\ref{tab:availability}, and the weight $\frac{1}{|A|}$ is fixed at $|A| = 4$. The aspect terms are used only in the aspect-based objective; models trained on the contrastive objective alone optimize $\mathcal{L}(t_\text{cls}, \mathcal{P}_\text{cls}, \mathcal{K}_\text{cls})$ by itself.

Whereas \citet{kong2022multiaspect} used dedicated weighting of the final aspect embeddings, and \citet{bi2024firstktokens} used \textit{CLS} gating to weight aspect embeddings accordingly, we did not find performance differences in using these approaches compared to regular \textit{CLS} pooling, and therefore decided to keep \textit{CLS} pooling for simplicity and flexibility, letting the model find the optimal attention distribution over the special aspect tokens.

\subsection{Training}

We train two versions for each model. The first is trained exclusively on the contrastive loss objective described in Equation~\ref{formula:contrastive}. The second is trained using the aspect-based objective formulated in Equation~\ref{formula:combined}. We train all models for 10 epochs and use a learning rate of $5\cdot10^{-5}$ with a cosine scheduler. The first six encoder layers of all models are frozen.
We add a new token $t$ for each aspect category and initialize their new columns in the embedding matrix with the mean embedding of all its possible text values. For comparison, all inputs are truncated to 512 tokens. We use stratified 5-fold cross-validation, stratifying by trial so that all reports of a trial fall in the same split. For computational reasons, we approximate $\mathcal{K}_a$ by only considering in-batch values for all possible aspects instead of all global values. Since we want the models to focus on non-trivial features we mask all found trial registration IDs, both during training and at inference; registration IDs present in a report are therefore never visible to the model in our evaluation.

\subsection{Evaluation}
As baselines, we use sparse retrieval methods trained on our corpus and transformer models pre-trained on biomedical and scientific data as introduced in Section \ref{section:representing_reports}. However, for better comparison, we choose versions that are fine-tuned on sentence-embedding tasks \cite{deka2022improvedsbert}. Additionally, we selected two state-of-the-art general-purpose embedding models, \textit{BGE-M3} by \citet{chen2024bgem3} and \textit{text-embedding-3-large}\footnote{\url{https://platform.openai.com/docs/guides/embeddings}} developed by \mbox{\textit{OpenAI}}.

\paragraph{Report-Trial Linkage}
Since we only have one positive candidate for each report, we evaluate the normalized precision at a recall value of 100\% ($\mathrm{nP}@100\%$) according to \citet{kusa2024normalisedrecall}. 
In a realistic human-in-the-loop scenario, the $\mathrm{nP}@100\%$ value gives an estimate of the correct trial's position in the retrieved candidate list which is the number of candidate trials a researcher must check until they find the relevant trial. In addition, we indicate the $\mathrm{R}@1$ value, which shows how well the system would theoretically perform under fully automatic conditions. In all scenarios, the report is considered the \textit{query} while the current trial centroids are considered the \textit{candidates}.

In the evaluation setting, we assume that reports will be added sequentially to a realistic study-based register. Therefore, the trial representations consist only of previous reports assigned to them. By calculating the cosine similarity of a new report to all existing trial centroids, we rank all possible trials. This ranking is then used to compute recall and precision metrics.

\paragraph{Medical Entity Linkage}
In a second scenario, we want to investigate how well the system can link existing medical concept descriptions from the database to new reports. For example, for the input \textit{Comparison of aripiprazole and risperidone} we want the system to suggest the terms \textit{aripiprazole} and \textit{risperidone} for the concept category \textit{intervention}. For the input \textit{Comparison of abilify and risperidone} we want the system to identify \textit{aripiprazole} as well since \textit{abilify} is a synonym. Therefore, we embed all possible values $S_a$ of a particular aspect $a$ using the same model and use the report embeddings ($t_a$ if available, $t_{cls}$ if not) to calculate similarities. Based on these similarities, we report normalized $\mathrm{nP}@100\%$.

\paragraph{Human Evaluation and Expert Survey}
To get more qualitative insights one senior medical researcher classified the failures of the best performing model on an unseen set of new reports. We consider it a failure if the correct trial candidate is not ranked at the first position ($\mathrm{R}@1$). For the failure classification, we first evaluate whether a human could resolve the report-trial linkage from the given information (title and abstract) alone. If not, we additionally evaluate whether the report's full-text would provide enough information to resolve the task. Moreover we did a small-scale expert-survey based on a subset of the failed items asking medical researchers of different experience levels to do the report-trial linkage manually. We presented them with eight reports to link.
For each report we give 2 possible candidate trials to keep the time effort reasonable. One of them was always the correct one. This task is designed to place survey participants in a realistic scenario. After solving the task we asked them to name the aspect which was used to resolve the task. They could choose between Authors, Number of Participants, Condition, Intervention, Outcome, Trial Registration ID, and Other (textual similarity, ...). The medical researchers are allowed to select multiple categories per report.

\begin{table*}[ht]
  \centering
  \begin{tabular}{lrlccccc}
    \hline
    \multicolumn{3}{c}{} & \multicolumn{2}{c}{\textbf{Report-Trial Linkage}} & \multicolumn{3}{c}{\textbf{Medical Entity Linkage}} \\
    \textbf{Model} & \textbf{Scale} & $\mathbf{e_{dim}}$ & $\mathbf{R@1}$ & $\mathbf{nP@100\%}$ & \textbf{Intervent.} & \textbf{Condition} & \textbf{Outcome} \\
    \hline
    TF-IDF Raw & - &768 & .554\footnotesize{$\pm.025$} & .632\footnotesize{$\pm.021$}  &  .172\footnotesize{$\pm.006$} & .301\footnotesize{$\pm.010$} & .046\footnotesize{$\pm.002$}   \\
    TF-IDF Concepts & - &768 & .662\footnotesize{$\pm.014$} & .733\footnotesize{$\pm.012$}  & - & - & -  \\
    \hline
    SciBERT$^\dagger$ & 110 &768 & .634\footnotesize{$\pm.024$} & .708\footnotesize{$\pm.018$}  &  .106\footnotesize{$\pm.005$} &  .288\footnotesize{$\pm.019$} & .019\footnotesize{$\pm.002$}  \\
    BioBERT$^\dagger$ & 110 &768&  .606\footnotesize{$\pm.015$} & .676\footnotesize{$\pm.016$}  &  .078\footnotesize{$\pm.003$} & .116\footnotesize{$\pm.005$} & .012\footnotesize{$\pm.002$}  \\
    BioMedBERT$^\dagger$ & 110 &768 & .726\footnotesize{$\pm.024$} & .792\footnotesize{$\pm.016$} & .206\footnotesize{$\pm.007$} & .419\footnotesize{$\pm.009$} & .017\footnotesize{$\pm.002$}   \\
    Specter2 & 110 & 768 & .714\footnotesize{$\pm.014$} & .790\footnotesize{$\pm.011$} & .158\footnotesize{$\pm.004$} & .381\footnotesize{$\pm.006$} & .023\footnotesize{$\pm.002$}   \\
    BGE-M3 & 560  & 1024 & .737\footnotesize{$\pm.017$} & .801\footnotesize{$\pm.013$} & .222\footnotesize{$\pm.009$} & .382\footnotesize{$\pm.013$} & .026\footnotesize{$\pm.001$}   \\
    BMRetriever  & 410  & 1024 & .746\footnotesize{$\pm.017$} & .812\footnotesize{$\pm.012$} & .170\footnotesize{$\pm.012$} & .311\footnotesize{$\pm.008$} & .021\footnotesize{$\pm.003$}   \\
    BMRetriever  & 7000  & 4096 & .788\footnotesize{$\pm.016$} & .847\footnotesize{$\pm.011$} & .271\footnotesize{$\pm.007$} & .468\footnotesize{$\pm.009$} & .050\footnotesize{$\pm.002$}   \\
    OpenAI & - & 3072 & .751\footnotesize{$\pm.018$} & .820\footnotesize{$\pm.013$} & .233\footnotesize{$\pm.005$} & .264\footnotesize{$\pm.010$} & .023\footnotesize{$\pm.003$}   \\
    \hline
    Specter2$^{C}$ & 110 & 768 & .839\footnotesize{$\pm.012$} & .892\footnotesize{$\pm.007$} & .218\footnotesize{$\pm.003$} & .101\footnotesize{$\pm.004$} & .038\footnotesize{$\pm.003$}  \\
    Specter2$^{C+A}$ & 110 & 768 & \textbf{.848}\footnotesize{$\pm.007$}  & \textbf{.899}\footnotesize{$\pm.004$} & \textbf{.510}\footnotesize{$\pm.006$} & \textbf{.613}\footnotesize{$\pm.033$} & \textbf{.209}\footnotesize{$\pm.003$} \\
    \hline
    BGE-M3$^{C}$ & 560 & 1024 & .864\footnotesize{$\pm.013$} & .908\footnotesize{$\pm.007$} & .175\footnotesize{$\pm.006$} & .136\footnotesize{$\pm.008$} & .021\footnotesize{$\pm.003$}  \\
    BGE-M3$^{C+A}$ & 560 & 1024 & \textbf{.867}\footnotesize{$\pm.012$} & \textbf{.911}\footnotesize{$\pm.008$} & \textbf{.502}\footnotesize{$\pm.006$} & \textbf{.628}\footnotesize{$\pm.014$} & \textbf{.185}\footnotesize{$\pm.004$} \\
    \hline
  \end{tabular}
  \caption{Mean and standard deviation values over all 5-fold splits. OpenAI refers to the \textit{text-embedding-3-large} model. Context was truncated to 512 tokens for all models. For models marked with $\dagger$, we choose versions fine-tuned on sentence-embedding tasks. $C$: fine-tuned on contrastive loss, $A$: fine-tuned on aspect loss. Bold marks the better of the two fine-tuned variants within each model group, not the column maximum. Scores for \textit{Intervention}, \textit{Condition}, and \textit{Outcome} are also given in $\mathrm{nP}@100\%$.}
  \label{tab:results}
\end{table*}

\section{Results and Discussion}
\label{sec:results}
Table~\ref{tab:results} reports all results. The comparison of different baseline models shows that even less domain-specific models, such as \textit{BGE-M3} and \textit{OpenAI}, still yield good results. However, none of the models achieve satisfactory performance in terms of precision values. Within the group of BERT\textsubscript{BASE}-scale models~\cite{devlin2018bert}, \textit{BioMedBERT} and \textit{Specter2} perform best. While the \textit{BMRetriever's} 7B version showed the most promising results, it was impossible to train it on the given hardware, and it would also limit later use in local, resource-restricted environments. We, therefore, selected \textit{BGE-M3} and \textit{Specter2} for further fine-tuning. 
Notably, OpenAI's general-purpose text-embedding-3-large outperforms all domain-specific BERT-scale models (BioBERT, SciBERT, BioMedBERT, Specter2) despite lacking any specific biomedical pretraining, suggesting that model scale and general-purpose training data can substitute for domain-specific pretraining at this task. This is consistent with current research showing that general-purpose embedding models can outperform domain-specific models on clinical tasks \citep{excoffier2024generalistsarebetter}; we likewise did not observe domain-specific models outperforming generalist models. However, this advantage disappears once models are fine-tuned on our task: both \textit{BGE-M3} and \textit{Specter2} clearly surpass OpenAI indicating that targeted task adaptation is more effective than either domain-specific pretraining or general-purpose scale alone.

The simple, sparse embedding approach alone has not yet delivered promising results. However, a targeted focus on the human-annotated medical concepts already leads to a substantial improvement across all areas, which in some cases can still keep up with the best dense retrieval approaches. Motivated by this observation, the effects of the annotated aspects on the dense embedding models are further investigated.

As shown in Table~\ref{tab:results}, fine-tuning on the contrastive-only task substantially improves the $\mathrm{R}@1$ and precision scores compared to the baselines. This gain, however, comes at the cost of concept-level structure: contrastive-only training degrades medical entity linkage, dropping \textit{Condition} from $.381$ to $.101$ for \textit{Specter2} and from $.382$ to $.136$ for \textit{BGE-M3}, i.e.\ clearly below their own untuned baselines. Adding the aspect loss term recovers this and goes well beyond it, raising the same scores to $.613$ and $.628$ respectively and improving all entity linkage categories by a factor of two or more, while leaving report-trial linkage unaffected or slightly improved. The aspect objective therefore restores human-interpretable concept structure essentially for free with respect to the primary task. Beyond the performance gains, aligning the embeddings with human annotations also enhances interpretability \citep{silva2020interpretabilityimageretrieval, kong2022multiaspect}, which is particularly important in healthcare \citep{huang2024explainable}. Scoring a trial by the maximum similarity to any of its individual reports rather than by their centroid leaves these numbers essentially unchanged, with the two aggregations agreeing to within .005 R@1 and .003 nP@100\% across all evaluated models. To qualitatively illustrate the retrieval behavior, Figure~\ref{fig:qual-40046} shows a successful linkage by the BGE-M3$^{C}$ model, while Figure~\ref{fig:qual-1927} demonstrates a failure case where a highly similar distractor trial is incorrectly ranked first.

\begin{table}[ht]
  \centering
  \begin{tabular}{lr}
    \hline
    \textbf{Model} & \textbf{nP@100\%}  \\
    \hline
    BGE-M3 & .049\footnotesize{$\pm.007$}  \\
    BGE-M3$^{C}$ & .294\footnotesize{$\pm.037$}  \\
    BGE-M3$^{C+A}$ & .865\footnotesize{$\pm.001$}  \\
    \hline
    Specter2 & .020\footnotesize{$\pm.002$} \\
    Specter2$^{C}$    & .013\footnotesize{$\pm.005$}  \\
    Specter2$^{C+A}$   & .874\footnotesize{$\pm.002$}  \\
    \hline
  \end{tabular}
  \caption{Performance improvement in extracting the numerical feature \textit{participants}.}
  \label{tab:numerical}
\end{table}

When evaluating precision values for the medical entity linkage, we observe that the numerical concept \textit{number of participants} generally performs worse on baseline models, mainly because these values are often not used consistently (\textit{50 total participants = 25 participants intervention + 25 participants control group}). When using transformer models, recognizing and solving simple arithmetic tasks is a known issue \cite{nogueira2021arithmetics}. However, training only on the simple contrastive loss already improves the participant prediction of \textit{BGE-M3} substantially (as can be seen in Table~\ref{tab:numerical}), suggesting a substantial importance for the final embedding task. Despite their relevance for medical abstract embeddings, numerical features like the number of participants might be heavily underrepresented in current general-purpose embedding models, suggesting the need for domain-adapted models in this area.

\paragraph{Human Evaluation} As the BGE-M3$^{C+A}$ showed the most promising results we evaluated this model on an unseen set of $222$ publications, a typical half-yearly yield of new reports. The correct trial was ranked first for $186$ of them ($\mathrm{R}@1 = .838$). With the help of a medical expert we classified the remaining $36$ failures. First we assessed whether title and abstract alone provided enough information to link the publication correctly: $24$ out of $36$ ($66.7\%$) could only be linked using the full-text or other additional information. Of those, $15$ mention a trial registration ID in the full-text, a promising sign for a production-ready prototype, since scanning for registration IDs is cheap compared to embedding models. For the $12$ publications resolvable from title and abstract alone, we additionally classified the decisive information: $7$ were resolved by matching the number of participants and $3$ by a trial ID in the abstract. The remaining two were a retraction notice naming its trial's title in its own abstract, and one case resolved by the mentioned interventions; in both the embedding model failed to represent the decisive information. This confirms that the language model did not sufficiently consider important information such as number of participants and interventions.

These results show that although the fine-tuned models link high-level medical concepts to reports better than the baselines, they still do not use those concepts in the report representation as a human would. This also confirms our earlier observation that numerical features remain difficult for language models at this scale.

\begin{figure}[h]
    \centering
    \includegraphics[width=\linewidth]{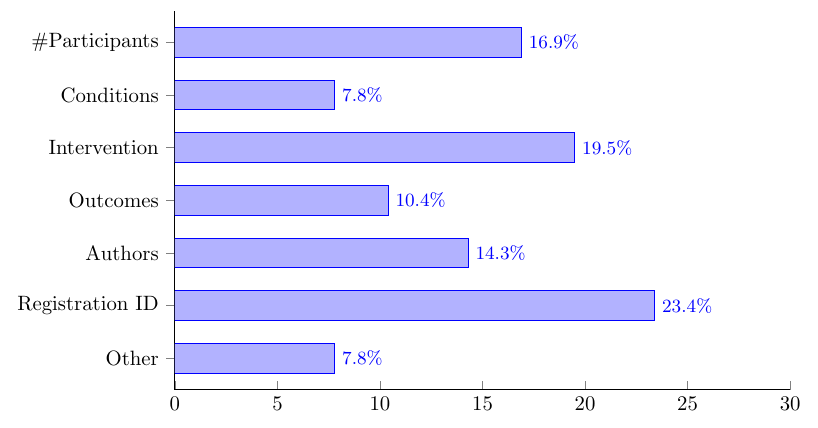}
    \caption{The aspects medical researchers used to decide if a report belongs to a trial. The bars visualize the percentage of all mentions of a specific aspect in the experts' answers.}
    \label{figure:reasons_for_selection}
\end{figure}

\paragraph{Expert Survey}
To get more insights about which concepts are important to human researchers solving the report-trial linkage task, we conducted a small expert survey asking medical experts to select the aspect which was most important in their decision making. Therefore we sampled eight reports the automatic approach struggled with. 
In total four medical experts did the questionnaire: two senior researchers and two doctoral students, all from the psychiatry research group described in Section~\ref{sec:dataset} and thus experienced with the study-based register and its schizophrenia trial domain. As shown in Figure \ref{figure:reasons_for_selection} the trial registration ID was the most important factor which is intuitive since it is easy to detect and link to the corresponding trial. More interesting is that the number of participants and the intervention seem to be among the most important signals, confirming our initial assumption that high-level medical concepts are meaningful for solving the task.

\section{Conclusion}
We created a novel, large-scale, expert-curated benchmark for report-trial linkage, filling a gap in the evaluation of language models for evidence-based medicine. Having such a benchmark is a first step towards automating or semi-automating this procedure, and is especially relevant for evaluating generative models that can make decisions, call tools, and request additional information. Our experiments show that contrastive fine-tuning on task-specific data allows models up to $60\times$ smaller (110M vs.\ 7B parameters) to outperform much larger general-purpose and domain-specific alternatives. Training on human-annotated medical concepts further improves the model's ability to extract those concepts, though the benefit for the downstream linkage task remains limited. Future work could explore hybrid dense-sparse retrieval approaches combining the semantic generalization of dense embeddings with the precision of exact concept and identifier matching, potentially addressing the numerical- and concept-representation weaknesses observed in this study. More broadly, our results underscore the need for targeted evaluation and adaptation when deploying language models in high-stakes domains such as healthcare.

\section*{Limitations}
Since the dataset we used only consists of documents related to the subdomain of schizophrenia, we aim to evaluate the model using out-of-distribution datasets as well. Additionally, given that we have some non-English texts in our dataset, we must consider this when comparing results, as some \textit{BERT} models are only pre-trained in English. Furthermore, in this work we only focus on the reports’ titles and abstracts, thus losing much information. Including the full-text and metadata, like citation graphs, in the linkage task could further improve the performance. 
Our evaluation assumes that a matching trial already exists in the register. In the live workflow, a report for which no suitable trial is found instead triggers a new trial record -- the case for the $16{,}125$ of $23{,}696$ reports ($68.0\%$) that are the first report of their trial, $13{,}366$ of which remain the only one. This link/create decision falls outside the pure information-retrieval setting evaluated here, but our dataset already contains the necessary ground truth, making its evaluation under a suitable setting a natural extension of this benchmark.
Additionally, our human evaluation and expert survey were conducted on a small sample, so these qualitative findings carry no statistical robustness and should be read only as an indication of a tendency, not as a reliable estimate.
Finally, the ground-truth links are single-annotator judgments (Section~\ref{sec:dataset}), so reported scores are measured against one expert's decisions rather than an adjudicated consensus, and the ceiling imposed by annotation noise is unknown.

\section*{Acknowledgements}
This research has been supported by the German Federal Ministry of Education and Research (BMBF) grant 16IS23069 Software Campus 3.0 (TU München). We would like to thank Habib Bartu Gökalp for his help in conducting the surveys, the survey participants from Klinikum rechts der Isar for their time and contributions, and the anonymous reviewers for their valuable feedback.

\bibliography{custom}

\clearpage
\onecolumn
\appendix

\section{Appendix}

\begin{figure*}[!ht]
\small\setlength{\fboxsep}{5pt}
{\scriptsize\color[RGB]{92,100,114}QUERY REPORT \textperiodcentered\ report~40046 \textperiodcentered\ 2021-02-10\par}
\vspace{2pt}
\noindent\colorbox[RGB]{234,238,246}{\begin{minipage}{\dimexpr\linewidth-2\fboxsep\relax}
{\textbf{Socioeconomic status and the effectiveness of treatment for first-episode psychosis}\par}
\smallskip OBJECTIVE: To assess whether patient socioeconomic status (SES) moderates the effectiveness of coordinated specialty care for first-episode psychosis and to investigate possible mechanisms. DATA SOURCES: A secondary analysis of data from the RAISE-ETP Trial, which was conducted from 2010-2014. STUDY DESIGN: RAISE-ETP was a cluster-randomized trial comparing a coordinated specialty care (CSC) intervention called NAVIG\ldots{}\par
\smallskip{\scriptsize \textbf{intervention:} community care \,\textperiodcentered\, \textbf{condition:} psychotic, first episode \,\textperiodcentered\, \textbf{outcome:} laboratory findings\par}
\end{minipage}}\par
\vspace{6pt}
{\scriptsize\color[RGB]{92,100,114}TOP 5 CANDIDATE TRIALS AS OF 2021-02-10\par}
\vspace{2pt}
\noindent\colorbox[RGB]{223,238,226}{\begin{minipage}{\dimexpr\linewidth-2\fboxsep\relax}
\textbf{\#1}\quad sim~0.8381 \quad study~23148\par
{\scriptsize\color[RGB]{92,100,114}report~29422 (2015-06-03) --- Cardiometabolic risk in patients with first-episode schizophrenia spectrum disorders: baseline results from the RAISE-ET\ldots{}\par}
{\scriptsize\color[RGB]{92,100,114}report~29482 (2015-06-03) --- The RAISE ETP study: initial results\par}
{\scriptsize\color[RGB]{92,100,114}report~29481 (2015-06-03) --- The NIMH RAISE ETP (Early Treatment Program): Initial results\par}
{\scriptsize\color[RGB]{92,100,114}\ldots{} and 35 more\par}
{\scriptsize \textbf{participants:} 404 \,\textperiodcentered\, \textbf{intervention:} early intervention \,\textperiodcentered\, \textbf{condition:} first episode, schizophrenia\par}
\end{minipage}}\par
\vspace{2pt}
\noindent\colorbox[RGB]{247,235,234}{\begin{minipage}{\dimexpr\linewidth-2\fboxsep\relax}
\textbf{\#2}\quad sim~0.4148\quad study~28665\par
{\scriptsize\color[RGB]{92,100,114}report~36018 (2017-07-14) --- A technology-enhanced intervention to reduce the duration of untreated psychosis through rapid identification and engage\ldots{}\par}
{\scriptsize \textbf{intervention:} screening, targeted provider education, education \,\textperiodcentered\, \textbf{condition:} psychotic \,\textperiodcentered\, \textbf{outcome:} psychosis\par}
\end{minipage}}\par
\vspace{2pt}
\noindent\colorbox[RGB]{247,235,234}{\begin{minipage}{\dimexpr\linewidth-2\fboxsep\relax}
\textbf{\#3}\quad sim~0.3559 \quad study~9697\par
{\scriptsize\color[RGB]{92,100,114}report~13395 (2006-12-16) --- The impact of an early detection team (LEO CAT) and GP education in first episode psychosis\par}
{\scriptsize \textbf{participants:} 58 \,\textperiodcentered\, \textbf{intervention:} education, early intervention \,\textperiodcentered\, \textbf{condition:} first episode \,\textperiodcentered\, \textbf{outcome:} pathways to care, duration of untreated psychosis\par}
\end{minipage}}\par
\vspace{2pt}
\noindent\colorbox[RGB]{247,235,234}{\begin{minipage}{\dimexpr\linewidth-2\fboxsep\relax}
\textbf{\#4}\quad sim~0.3550 \quad study~9703\par
{\scriptsize\color[RGB]{92,100,114}report~13402 (2006-12-16) --- Researching the effect of Assertive Community Treatment (ACT) for first episode psychosis: the use of peer-interviewers \ldots{}\par}
{\scriptsize \textbf{participants:} 100 \,\textperiodcentered\, \textbf{intervention:} assertive community treatment \,\textperiodcentered\, \textbf{condition:} first episode, psychotic \,\textperiodcentered\, \textbf{outcome:} success, empowerment scale +, self esteem scale\par}
\end{minipage}}\par
\vspace{2pt}
\noindent\colorbox[RGB]{247,235,234}{\begin{minipage}{\dimexpr\linewidth-2\fboxsep\relax}
\textbf{\#5}\quad sim~0.3297\quad study~18766\par
{\scriptsize\color[RGB]{92,100,114}report~23473 (2012-01-23) --- Family history of psychosis in addition to medication adherence predicting relapse during a 3-year follow-up of first-ep\ldots{}\par}
{\scriptsize \textbf{participants:} 174 \,\textperiodcentered\, \textbf{intervention:} early intervention, specialized \,\textperiodcentered\, \textbf{condition:} first episode, relapse, psychotic \,\textperiodcentered\, \textbf{outcome:} scale for assesment of positive symptoms +, social function, scale for assessment of negative symptoms +\par}
\end{minipage}}\par
\vspace{2pt}
\caption{Retrieval example (BGE-M3$^{C}$, fold 4). The query report is shown on top (abstract truncated), followed by the five highest-scoring trial candidates (displaying up to four report titles per trial). The ground-truth trial is shaded green, while incorrect candidates are shaded red. Trials are represented exclusively by reports published prior to the query, accurately reflecting the registry state on 2021-02-10. In this instance, the model successfully links the query to the \textit{RAISE-ETP} trial at rank 1.}
\label{fig:qual-40046}
\end{figure*}

\begin{figure*}[!ht]
\small\setlength{\fboxsep}{5pt}
{\scriptsize\color[RGB]{92,100,114}QUERY REPORT \textperiodcentered\ report~1927 \textperiodcentered\ 2000-09-26\par}
\vspace{2pt}
\noindent\colorbox[RGB]{234,238,246}{\begin{minipage}{\dimexpr\linewidth-2\fboxsep\relax}
{\textbf{Efficacy and tolerability of risperidone in different dose levels}\par}
\smallskip Risperidone was compared in 2 double blind studies with haloperidol and perphenazine in SCHIZophrenic psychoses. According to the maximal daily dose achieved the risperidone group was divided in 4 subgroups and the risperidone efficacy and tolerability in these groups were compared both mutually and in relation to the baseline. With all doses a good global antipsychotic efficacy has been observed. There were no stati\ldots{}\par
\smallskip{\scriptsize \textbf{intervention:} risperidone, perphenazine \,\textperiodcentered\, \textbf{condition:} catatonia, schizophrenia \,\textperiodcentered\, \textbf{outcome:} catatonia, extrapyramidal symptoms\par}
\end{minipage}}\par
\vspace{6pt}
{\scriptsize\color[RGB]{92,100,114}TOP 5 CANDIDATE TRIALS AS OF 2000-09-26\par}
\vspace{2pt}
\noindent\colorbox[RGB]{247,235,234}{\begin{minipage}{\dimexpr\linewidth-2\fboxsep\relax}
\textbf{\#1}\quad sim~0.5828\quad study~436\par
{\scriptsize\color[RGB]{92,100,114}report~454 (2000-08-02) --- Double-blind comparison of risperidone and haloperidol in schizophrenic and schizoaffective psychoses\par}
{\scriptsize \textbf{participants:} 62 \,\textperiodcentered\, \textbf{intervention:} haloperidol, risperidone \,\textperiodcentered\, \textbf{condition:} schizoaffective disorder, schizophrenia, acute \,\textperiodcentered\, \textbf{outcome:} brief psychiatric rating scale\par}
\end{minipage}}\par
\vspace{2pt}
\noindent\colorbox[RGB]{223,238,226}{\begin{minipage}{\dimexpr\linewidth-2\fboxsep\relax}
\textbf{\#2}\quad sim~0.5600\quad study~1815\par
{\scriptsize\color[RGB]{92,100,114}report~1899 (2000-09-22) --- Risperidone vs. perphenazine - a double-blind comparison and prolactin plasma levels\par}
{\scriptsize \textbf{participants:} 46 \,\textperiodcentered\, \textbf{intervention:} risperidone, perphenazine \,\textperiodcentered\, \textbf{condition:} schizophrenia, acute \,\textperiodcentered\, \textbf{outcome:} extrapyramidal symptoms, prolactin level, brief psychiatric rating scale\par}
\end{minipage}}\par
\vspace{2pt}
\noindent\colorbox[RGB]{247,235,234}{\begin{minipage}{\dimexpr\linewidth-2\fboxsep\relax}
\textbf{\#3}\quad sim~0.5522\quad study~238\par
{\scriptsize\color[RGB]{92,100,114}report~256 (2000-08-01) --- Dyskinesia in psychotic patients\par}
{\scriptsize \textbf{participants:} 147 \,\textperiodcentered\, \textbf{intervention:} risperidone \,\textperiodcentered\, \textbf{condition:} chronic-persistent, schizophreniform, tardive dyskinesia, schizophrenia \,\textperiodcentered\, \textbf{outcome:} uku side effect rating scale, involuntary movements, extrapyramidal symptom rating scale 1, dyskinetic / hyperkinetic symptoms, movement disorders\par}
\end{minipage}}\par
\vspace{2pt}
\noindent\colorbox[RGB]{247,235,234}{\begin{minipage}{\dimexpr\linewidth-2\fboxsep\relax}
\textbf{\#4}\quad sim~0.4993\quad study~591\par
{\scriptsize\color[RGB]{92,100,114}report~632 (2000-08-14) --- Risperidone versus haloperidol in the treatment of chronic schizophrenic inpatients: a multicentre double-blind comparat\ldots{}\par}
{\scriptsize\color[RGB]{92,100,114}report~633 (2000-08-14) --- Ventricular enlargement, clinical correlates and treatment outcome in chronic schizophrenic inpatients\par}
{\scriptsize \textbf{participants:} 44 \,\textperiodcentered\, \textbf{intervention:} haloperidol, risperidone \,\textperiodcentered\, \textbf{condition:} chronic-persistent, schizophrenia \,\textperiodcentered\, \textbf{outcome:} positive and negative syndrome scale for schizophrenia, nurses observation scale for inpatient evaluation, global improvement / deterioration, schedule for affective disorders and schizophrenia\par}
\end{minipage}}\par
\vspace{2pt}
\noindent\colorbox[RGB]{247,235,234}{\begin{minipage}{\dimexpr\linewidth-2\fboxsep\relax}
\textbf{\#5}\quad sim~0.4977\quad study~6421\par
{\scriptsize\color[RGB]{92,100,114}report~1059 (2000-08-22) --- Risperidone versus perphenazine in the treatment of chronic schizophrenic patients with acute exacerbations\par}
{\scriptsize \textbf{participants:} 107 \,\textperiodcentered\, \textbf{intervention:} risperidone, perphenazine \,\textperiodcentered\, \textbf{condition:} chronic-persistent, schizophrenia, acute \,\textperiodcentered\, \textbf{outcome:} positive and negative syndrome scale for schizophrenia, mental state, clinical global impression, brief psychiatric rating scale\par}
\end{minipage}}\par
\vspace{2pt}
\caption{Retrieval example (BGE-M3$^{C}$, fold 4). Using the same visual conventions as Figure~\ref{fig:qual-40046}, this example illustrates a retrieval failure: the model incorrectly ranks a highly similar distractor trial at the first position, placing the ground-truth trial at rank 2.}
\label{fig:qual-1927}
\end{figure*}

\end{document}